\documentclass{article}
\usepackage[margin=1in]{geometry}
\usepackage{graphicx} %
\usepackage{amsmath,amssymb,amsthm}
\usepackage[dvipsnames]{xcolor}
\usepackage{algorithm}
\usepackage{algpseudocode}
\usepackage{tikz}
\usetikzlibrary{positioning,arrows.meta}
\usepackage[numbers,sort]{natbib}
\usepackage[hidelinks]{hyperref}
\usepackage[capitalise]{cleveref}
\crefname{ALG@line}{line}{lines}
\newcounter{algblock}
\AddToHook{env/algorithmic/begin}{\stepcounter{algblock}}
\makeatletter
\providecommand*{\theHALG@line}{}
\renewcommand*{\theHALG@line}{\arabic{algblock}.\arabic{ALG@line}}
\makeatother
\usepackage{artefacts}
\usepackage{booktabs}

\artefactdefine{mthSimRuns}{\num{100000}}
\artefactdefine{resSimBaseAte}{\num{-0.1}}
\artefactdefine{resSimBaseErr}{\num{3.9}}
\artefactdefine{resSimBaseMse}{\num{15.6}}
\artefactdefine{resSimBaseTime}{\num{-34}}
\artefactdefine{resSimFoldsAte}{\num{0.0}}
\artefactdefine{resSimFoldsErr}{\num{4.0}}
\artefactdefine{resSimFoldsMse}{\num{3.6}}
\artefactdefine{resSimFoldsTime}{\num{-41}}
\artefactdefine{resSimLargeAte}{\num{0.1}}
\artefactdefine{resSimLargeErr}{\num{1.5}}
\artefactdefine{resSimLargeMse}{\num{1.5}}
\artefactdefine{resSimLargeTime}{\num{-30}}
\artefactdefine{resSimRepetitionAte}{\num{-4.0}}
\artefactdefine{resSimRepetitionErr}{\num{-1.3}}
\artefactdefine{resSimRepetitionMse}{\num{-9.8}}
\artefactdefine{resSimRepetitionTime}{\num{-12}}
\artefactdefine{resSimStableAte}{\num{-0.1}}
\artefactdefine{resSimStableErr}{\num{0.3}}
\artefactdefine{resSimStableMse}{\num{2.8}}
\artefactdefine{resSimStableTime}{\num{-32}}
\artefactdefine{resSimSteinerAte}{\num{0.0}}
\artefactdefine{resSimSteinerErr}{\num{2.6}}
\artefactdefine{resSimSteinerMse}{\num{5.3}}
\artefactdefine{resSimSteinerTime}{\num{-56}}

\newcommand{\githubrepo}[1]{\href{https://github.com/#1}{\nolinkurl{github.com/#1}}}
\newcommand{\var}[1]{\mathtt{#1}}
\newcommand{\test}{\textcolor{BrickRed}{\var{test}}}
\newcommand{\val}{\textcolor{RoyalBlue}{\var{val}}}
\newcommand{\err}{\var{err}}
\newcommand{\cmt}[1]{\textcolor{gray}{\textit{#1}}}
\newcommand{\kw}[1]{\textbf{#1}}
\newcommand{\fn}[1]{\textsc{#1}}
\newcommand{\namedcref}[1]{\cref{#1} (\nameref{#1})}
\newcommand{\Namedcref}[1]{\Cref{#1} (\nameref{#1})}

\theoremstyle{plain}
\newtheorem{proposition}{Proposition}
\newtheorem{lemma}{Lemma}
\newtheorem{corollary}{Corollary}

\usepackage{deferproofs}
\algrenewcommand\algorithmicfor{\kw{for}}
\algrenewcommand\algorithmicdo{\kw{do}}
\algrenewcommand\algorithmicend{\kw{end}}
\algrenewcommand\algorithmicrequire{\kw{Input:}}
\algrenewcommand\algorithmiccomment[1]{\hfill\cmt{\(\triangleright\) #1}}

\title{Faster Nested Cross-Validation}

\usepackage{authblk}
\author[1]{Alejandro Schuler}
\author[2]{Oliver J.~Hines}
\affil[1]{University of California, Berkeley, CA, USA}
\affil[2]{Columbia University, New York, NY, USA}

\date{December 2026}

\begin{document}

\maketitle

\begin{abstract}
Nested cross-validation (CV) and cross-validated cross-fitting are extremely popular for estimating generalization error and performing statistical inference based on predictive models. 
Most implementations of nested CV randomly split the ``in-sample'' data from the outer CV loop into folds for the inner CV loop, since this allows for use of the same code. 
In this paper we draw attention to a simple, but apparently largely unknown, fact: if one runs $(V-1)$-fold CV inside of $V$-fold CV, the same folds can be used for both loops, which \textit{halves} the amount of fitting required. 
We also generalize the idea: we propose a Steiner system cross-validation scheme that allows for fewer than $V-1$ internal folds while still reusing fits.
Using theory and simulation, we show that any statistical downside to doing this is usually small.
To our knowledge, no major software package and very little application or simulation code takes advantage of this time-saving optimization, despite its simplicity.
\end{abstract}

\section{Introduction}
\label{sec:intro}

Split-sample validation estimates how well a function-learning procedure works by applying the learning procedure to one part of the data sample (the training set), and measuring predictive performance on the remaining held-out data (the test set).
Cross-validation (CV) applies split-sample validation in a round-robin process that allows fuller use of the data.
In $V$-fold CV, the data are split at random into $V$ folds of about equal size: each fold is held out once and the losses on the held-out folds are averaged.
\citet{allen1974}, \citet{stone1974} and \citet{geisser1975} formalized the idea in the 1970s. 
\citet{Arlot2010-dh} survey a number of variants.

Cross-validation estimates generalization error, so it can also be used for model selection and hyperparameter tuning. 
If the same CV loop is used for selection and error estimation, the error estimate is optimistic because it does not account for the model selection \cite{varma2006, cawley2010}.
Nested CV removes this bias by nesting the procedure: an outer loop splits the data into outer folds, each of which serves as a test set. 
For each outer fold, the remaining data are split into inner folds. 
The inner folds take turns playing the role of a validation set, with the other inner folds assigned to the training set.
\citet{stone1974} already identified the distinction between cross-validatory choice and cross-validatory assessment.
More recently, \citet{bates} showed that the usual confidence intervals for generalization error that are built from CV can cover far less often than their nominal level, and they used nested CV to estimate the \textit{variance} of the CV estimate and correct the intervals.

Nested cross-validation also appears in debiased estimators that are popular in causal inference applications. 
In that setting, the goal is to estimate the value of a scalar or vector estimand by first learning one or more ``nuisance'' functions.
Double/debiased machine learning \cite{Chernozhukov2018-hu} and cross-validated targeted maximum likelihood estimation \cite{Zheng2010-zd} both use ``cross-fitting'' to ensure $\sqrt n$-convergence of the estimator.
Each nuisance function that needs to be estimated (e.g. propensity score or outcome regression) is fit on all folds but one and evaluated on the held-out fold.
The final estimator combines these held-out evaluations.
In practice, the nuisance learners are tuned, or combined in an ensemble \cite{Laan2007-ik}, using inner CV on each training set.
This is nested CV in which the outer loop produces an estimate of some learner-independent parameter of the data-generating distribution instead of an estimate of the prediction error.

Nested CV is computationally expensive.
With $V$ outer folds, $V'$ inner folds and a grid $\Lambda$ of candidate tuning parameters, nested CV requires $|\Lambda|VV' + V$ function fits.

\section{Faster Cross-Validation}
\label{sec:aligned}

The standard nested CV loop for model selection and error estimation is given in \cref{alg:nested}, alongside the ``aligned'' variant, which we describe shortly.
Let $n$ be the number of observations in the data.
Let $\Lambda$ be a finite tuning grid, with $|\Lambda|$ tuning parameters, and let $\lambda \in \Lambda$ denote one of these tuning parameters.
The tuning grid $\Lambda$ is fully general and may include different learning algorithms (e.g. random forest vs. neural net), different hyperparameters, etc.
In this paper, we use the single term ``nested CV'' to refer to nested CV for the purposes of estimating test error, doing inference on generalization error, cross-validated cross-fitting, etc.
Similar algorithms for statistical parameter estimation are obtained by replacing the error estimates with parameter estimates.

\begin{algorithm}[t]
\caption{Standard and aligned nested cross-validation.
The two versions differ only at line~\ref{line:inner}.
The standard version (left) splits the in-sample data again, and the aligned version (right) reuses the outer folds.}\label{alg:nested}
\small
\centering
\pgfmathsetmacro{\boxw}{0.48}
\pgfmathsetmacro{\gap}{0.45}
\pgfmathsetmacro{\hsep}{8}
\pgfmathsetlengthmacro{\sidew}{\boxw*\linewidth}
\pgfmathsetlengthmacro{\fullw}{2*\sidew+\hsep pt+8pt}
\makebox[\linewidth][c]{%
\begin{tikzpicture}[
  code/.style={draw=gray!60, rounded corners=2pt, inner sep=4pt, anchor=north},
  branch/.style={code, fill=#1},
  flow/.style={-{Stealth[length=5pt]}, gray},
]
\node[code] (top) {\begin{minipage}{\fullw}
\begin{algorithmic}[1]
\Require $\var{data}$, tuning grid $\Lambda$, number of outer folds $V$, number of inner folds $V'$ (standard version only)
\State $\var{outer\_folds} \gets \fn{split}(\var{data}; V)$
\For{$\test \in \var{outer\_folds}$}
\algstore{beforeinner}
\end{algorithmic}
\end{minipage}};
\node[branch=white, below=\gap cm of top.south west, anchor=north west] (std) {\begin{minipage}{\sidew}
\textbf{Standard}
\begin{algorithmic}[1]
\setcounter{ALG@line}{2}
\State $\var{inner\_folds} \gets \fn{split}(\var{outer\_folds} \setminus \test; V')$
\end{algorithmic}
\end{minipage}};
\node[branch=Goldenrod!25, below=\gap cm of top.south east, anchor=north east] (ali) {\begin{minipage}{\sidew}
\textbf{Aligned}
\begin{algorithmic}[1]
\setcounter{ALG@line}{2}
\State $\var{inner\_folds} \gets \var{outer\_folds} \setminus \test$\label{line:inner}
\end{algorithmic}
\end{minipage}};
\node[code, below=\gap cm of std.south west, anchor=north west] (rest) {\begin{minipage}{\fullw}
\begin{algorithmic}[1]
\algrestore{beforeinner}
\addtocounter{ALG@line}{1}
  \For{$\val \in \var{inner\_folds}$}
    \For{$\lambda \in \Lambda$}
      \State $f_{-\val,-\test,\lambda} \gets \fn{fit}(\var{inner\_folds} \setminus \val;\, \lambda)$
      \State $\err_{\val,-\test,\lambda} \gets \fn{loss}(f_{-\val,-\test,\lambda},\, \val)$
    \EndFor
  \EndFor
  \State $\err_{-\test,\lambda} \gets \fn{mean}_{\val}\; \err_{\val,-\test,\lambda}$ for each $\lambda \in \Lambda$ \Comment{mean across $\val$}
  \State $\lambda^* \gets \arg\min_{\lambda \in \Lambda} \err_{-\test,\lambda}$
  \State $f_{-\test,\lambda^*} \gets \fn{fit}(\var{outer\_folds} \setminus \test;\, \lambda^*)$
  \State \cmt{estimate test error, etc. using $f_{-\test,\lambda^*}$ and $\test$}
\EndFor
\end{algorithmic}
\end{minipage}};
\draw[flow] (top.south) -- (std.north);
\draw[flow] (top.south) -- (ali.north);
\draw[flow] (std.south) -- (rest.north);
\draw[flow] (ali.south) -- (rest.north);
\end{tikzpicture}}
\end{algorithm}

In standard nested CV, each ``in-sample'' dataset of the outer CV loop is randomly re-split. 
When there are $V$ outer folds and $V'$ inner folds, this requires $|\Lambda| V V'$ fits in the inner loop, plus $V$ more in the outer loop, for a total of $|\Lambda| V V' + V$. 

In what we call ``aligned'' nested CV, the outer folds that are not being held out are reused as the inner folds.
In this case, $V'=V-1$ is fixed and the total number of fits is $|\Lambda| V(V-1) + V$.
From a theoretical perspective, the key aspect of cross-validation is preserved either way: all losses or estimates are calculated on data held-out from the fitting. 
Aligned nested CV has been used before \cite{bates, cao-masters}, but is not implemented by default in any commonly-used packages that we know of.

Aligned nested CV allows for a meaningful computational speedup that comes from two facts.
First, the fold alignment means that the test and validation folds are interchangeable:
the \textit{same} fold of data will play the role of each $\val$ and $\test$ at different points throughout the CV loops.
Second, for any fixed held-out test and validation sets $\test$ and $\val$,  
$$
f_{-\val, -\test,\lambda} = f_{-\test,-\val,\lambda}.
$$
That is, from the perspective of fitting a learner in the inner loop, it does not matter which fold was held out as test and which as validation.

Together, these two facts imply that the standard loop shown in \cref{alg:nested} is inefficient for aligned nested CV: it fits the same function $f_{-\val, -\test,\lambda}$ \textit{twice}.
Half of all the $|\Lambda| V(V-1)$ inner loop fits are redundant and could be cached. 
This is a meaningful speedup, especially in simulation studies where cross-validation must be repeated multiple times or in big-data settings where each individual fit is slow.
The speedup comes at no first-order statistical cost since aligned nested CV holds out data in the same way as standard nested CV.

Despite how common nested CV is, how meaningful the speedup is, and how trivial the modification is to attain it, aligned nested CV with the caching trick is rarely used.
None of the major machine learning packages\footnote{
We checked scikit-learn, xgboost, H2O in python, mlr3, tidymodels, caret, SuperLearner in R, MLJ in Julia, and the Stats and ML toolbox in MATLAB.
} in high-level languages that provide CV functionality allow for caching fits.
Scikit-learn comes the closest, but caching is only possible with awkward constructions, e.g. using \texttt{Pipeline(memory=...)} and \texttt{LeaveOneGroupOut()}.
Of course, programming custom CV caching logic on top of these packages is fairly straightforward, but users often will use built-in CV implementations for convenience or reliability.

To our knowledge, this speedup has only been exploited in a small handful of papers or code repositories (several AI-assisted literature and code searches did not surface any other examples).
The \texttt{nestedcv} code that accompanies \citet{bates} fits each unordered pair of held-out folds once, but this fact is not mentioned in the paper.
\citet{hines-tevim} use a version of aligned nested cross-fitting to estimate a conditional average treatment effect and pseudo-outcome simultaneously, and the \texttt{RoCE} code of \citet{roce} includes an augmented inverse probability weighting (AIPW) estimator that uses the same approach.
However, neither paper justifies this choice, or explains why aligned nested CV is more computationally efficient than rerandomizing the inner folds.
We could find only two papers that quantify the speedup: \citet{cao-stringer} and \citet{cao-masters} count the cost of their nested CV at a fixed tuning parameter as $V(V+1)/2$ fits per repetition ``after removing some redundant computations''.

\subsection{Steiner System CV}
\label{sec:steiner}

In this section we propose Steiner System CV as a generalization of aligned nested CV that allows fewer inner folds $V' \leq V-1$. 
Steiner CV allows even \textit{more} caching than aligned nested CV.
In standard (unaligned, rerandomized) nested CV, $VV'$ inner fits are required per tuning parameter, whereas our method only requires $VV'/(1+(V-1)/V')$ fits.
When $V' = V-1$, this recovers the halving behavior we have already discussed.
But with $V' < V-1$ even more savings are possible.
For example, Steiner System CV with $V=13$ and $V'=4$ requires a \textit{quarter} as many tuning fits as standard nested CV. 

Our construction uses an object from combinatorial design called a Steiner system.
Label the $V$ outer folds $1,\dots,V$, and let $\mathcal V := \{1,\dots,V\}$ be the set of these labels.
For an integer $m$ with $2 \le m \le V$, a Steiner system $S(2,m,V)$ on these labels is a collection $\mathcal{B}$ of $m$-element subsets of the label set $\mathcal V$, called blocks, such that every pair of distinct labels lies in exactly one block \cite{colbourn2007handbook}.

\begin{figure}[t]
\centering
\begin{tikzpicture}
\pgfmathsetmacro{\dx}{1.3}
\pgfmathsetmacro{\dy}{0.5}
\pgfmathsetmacro{\r}{0.11}
\pgfmathsetmacro{\lw}{0.8}
\foreach \v in {1,...,7} {
  \node[anchor=east, font=\small] at (0.3, -\v*\dy) {fold \v};
  \draw[gray!20] (0.5, -\v*\dy) -- (7*\dx+0.2, -\v*\dy);
}
\foreach \c/\a/\b/\d/\hit in {1/1/2/3/1, 2/1/4/5/1, 3/1/6/7/1, 4/2/4/6/0, 5/2/5/7/0, 6/3/4/7/0, 7/3/5/6/0} {
  \pgfmathsetmacro{\x}{\c*\dx}
  \node[font=\footnotesize, anchor=south] at (\x, -0.5*\dy+0.05) {$\{\a,\b,\d\}$};
  \foreach \v in {1,...,7}
    \fill[gray!25] (\x, -\v*\dy) circle (\r);
  \ifnum\hit=1
    \draw[RoyalBlue, line width=\lw pt] (\x, -\a*\dy) -- (\x, -\d*\dy);
    \fill[BrickRed] (\x, -\a*\dy) circle (\r);
    \fill[RoyalBlue] (\x, -\b*\dy) circle (\r);
    \fill[RoyalBlue] (\x, -\d*\dy) circle (\r);
  \else
    \draw[black!70, line width=\lw pt] (\x, -\a*\dy) -- (\x, -\d*\dy);
    \foreach \v in {\a,\b,\d}
      \fill[black!70] (\x, -\v*\dy) circle (\r);
  \fi
}
\end{tikzpicture}
\caption{The Steiner system $S(2,3,7)$ \cite{colbourn2007handbook}.
Each row is one of the $V=7$ outer folds, and each column is one block, with the folds of the block joined by a bar.
Every pair of folds lies together in exactly one column.
For each tuning parameter, Steiner system CV makes one inner fit per column, on the data outside the three folds of that block.
The colored columns are the blocks that contain fold~1.
When fold~1 is the \textcolor{BrickRed}{test} fold, these blocks give its inner \textcolor{RoyalBlue}{validation} folds $\{2,3\}$, $\{4,5\}$ and $\{6,7\}$.}
\label{fig:steiner-fano}
\end{figure}
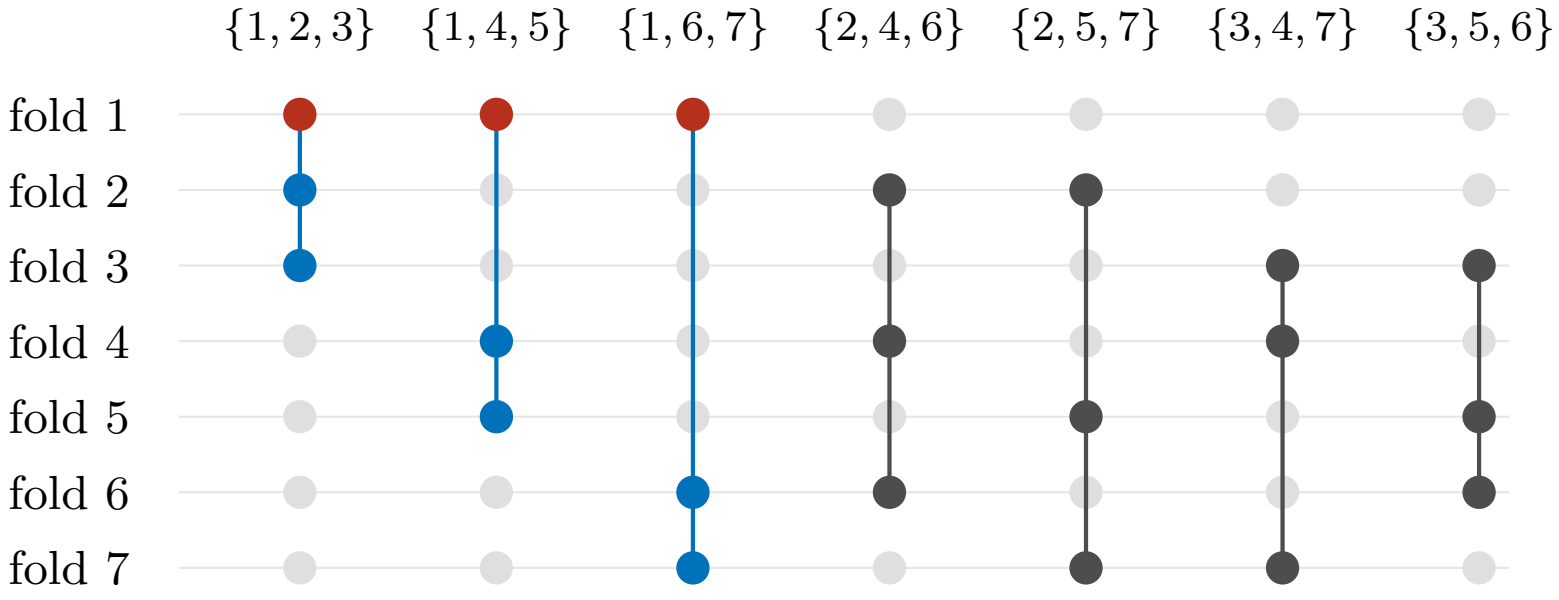

The number of blocks in a $S(2,m,V)$ Steiner system is $|\mathcal{B}| = V(V-1)/\{m(m-1)\}$, which can be seen by counting pairs.
In the rest of this section, $v \in \mathcal V$ denotes the label of an outer fold.
Counting only the pairs that contain a fixed label $v$ shows that $v$ lies in exactly $(V-1)/(m-1)$ blocks.
\Cref{fig:steiner-fano} shows an example with $V=7$ outer folds and block size $m=3$.

Steiner system CV uses the blocks to define the inner folds.
When outer fold $v$ is held out as $\test$, its inner validation folds are the sets
\[
\mathcal V_v =\{\, B \setminus \{v\} : B \in \mathcal{B},\ v \in B \,\},
\]
one for each block that contains $v$.
For example, in \cref{fig:steiner-fano}, when $v=1$, the inner folds are $\{2,3\}$, $\{4,5\}$, and $\{6,7\}$, written in terms of the outer fold labels.
There are a total of $V' = |\mathcal V_v| = (V-1)/(m-1)$ inner folds for each $v$, which is also the number of blocks that contain each fold label.

Instead of each inner fold being one of the outer folds, as it is in aligned nested CV, each inner fold in Steiner system CV is a \textit{set} of outer folds, disjoint with the others (for each outer test fold).
That is, for each $v$, each inner validation fold in $\mathcal V_v$ is disjoint from the others, and $\mathcal V_v$ together with $\{v\}$ forms a partition of the label set $\mathcal V$.
These properties follow immediately from the definition of a Steiner system.

The fit caching in Steiner system CV happens within the blocks. 
When $v=1$ is the outer test fold, the first block of \cref{fig:steiner-fano} with validation fold $\{2,3\}$ gives the training set $\{4,5\} \cup \{6,7\}$. 
This is the same training set that is needed when $v=2$ is the outer test fold and $\{1,3\}$ is the inner validation fold, and also when $v=3$ is the test fold and $\{1,2\}$ the validation fold. 
Therefore we can reuse this fit three times: once for each of the elements in the block.
More generally, for each block $B \in \mathcal{B}$, the fit trained on the outer folds with labels in $\mathcal V \setminus B$ is used for each of the $m$ test folds $v \in B$, paired with the validation folds $B \setminus \{v\}$.
\cref{alg:steiner} shows the full pseudo-code.
When the block size is $m=2$ Steiner system CV reduces to aligned nested CV since every possible pair of outer folds is a block.

Steiner systems do not exist for every number of outer folds $V$ and block size $m$.\footnote{
Moreover, some systems are not unique. For example, in $S(2,3,13)$, the 13 folds can be assigned into blocks of 3 in two different ways, independently of relabeling the folds \cite{colbourn2007handbook}. These are usually named by their ``base blocks'', e.g. ``$\{0,1,4\}$ and $\{0,2,7\}$ mod $13$''. The choice of which configuration to use does not affect the computation.
}
It must be that the number of blocks $|\mathcal{B}| = V(V-1)/\{m(m-1)\}$ and the number of inner folds $V' = (V-1)/(m-1)$ are integers, but even that by itself does not guarantee existence of the Steiner system $S(2,m,V)$ \cite{colbourn2007handbook}.
\Cref{tab:steiner-small} lists every number of outer folds $V$ and block size $m$ with $3 \le m < V < 20$ for which a Steiner system $S(2,m,V)$ exists, along with its number of inner fits per tuning parameter, $|\mathcal{B}| = VV'/m$.

\subsection{Package}

We have implemented Steiner CV as a scikit-learn \cite{Pedregosa2011-px} compatible python package, available at \githubrepo{alejandroschuler/steiner-cv}.
The package allows the user to use all the standard scikit-learn helpers and tools, select from pre-built Steiner configurations, or construct their own.

\begin{table}[t]
\centering
\begin{tabular}{rrrrrc}
\hline
outer & block & inner & \multicolumn{2}{c}{inner fits per $\lambda$} & inner \\
folds $V$ & size $m$ & folds $V'$ & Steiner & standard & training size \\
\hline
7  & 3 & 3 & 7  & 21  & $0.57n$ \\
9  & 3 & 4 & 12 & 36  & $0.67n$ \\
13 & 3 & 6 & 26 & 78  & $0.77n$ \\
13 & 4 & 4 & 13 & 52  & $0.69n$ \\
15 & 3 & 7 & 35 & 105 & $0.80n$ \\
16 & 4 & 5 & 20 & 80  & $0.75n$ \\
19 & 3 & 9 & 57 & 171 & $0.84n$ \\
\hline
\end{tabular}
\caption{Every number of outer folds $V$ and block size $m$ with $3 \le m < V < 20$ for which a Steiner system $S(2,m,V)$ exists. Besides these it is always possible to use $m=2$ for every number of outer folds $V$, giving $V'=V-1$ inner folds.}
\label{tab:steiner-small}
\end{table}

\begin{algorithm}[t]
\caption{Steiner system nested cross-validation.
The first loop makes one inner fit per block and tuning parameter and uses it for each of the $m$ outer folds in the block.
The second loop is the outer loop of \cref{alg:nested}.}\label{alg:steiner}
\small
\begin{algorithmic}[1]
\Require $\var{data}$, tuning grid $\Lambda$, number of outer folds $V$, block size $m < V$ such that a Steiner system $S(2,m,V)$ exists
\State $\var{outer\_folds} \gets \fn{split}(\var{data}; V)$
\State $\mathcal{B} \gets \fn{steiner\_sys}(\var{outer\_folds}; V, m)$ \Comment{blocks of an $S(2,m,V)$ on the outer folds}
\For{$B \in \mathcal{B}$}
  \For{$\lambda \in \Lambda$}
    \State $f_{-B,\lambda} \gets \fn{fit}(\var{outer\_folds} \setminus B;\, \lambda)$ \Comment{one fit per block}
    \For{$\test \in B$}
      \State $\val \gets B \setminus \test$
      \State $\err_{\val,-\test,\lambda} \gets \fn{loss}(f_{-B,\lambda},\, \val)$ \Comment{$f_{-B,\lambda} = f_{-\val,-\test,\lambda}$}
    \EndFor
  \EndFor
\EndFor
\State \cmt{$\err$ now holds $V V' |\Lambda|$ losses: for each $\test$, one for each of its $V'$ validation folds $\val$ and each tuning parameter $\lambda$}
\For{$\test \in \var{outer\_folds}$}
  \State $\err_{-\test,\lambda} \gets \fn{mean}_{\val}\; \err_{\val,-\test,\lambda}$ for each $\lambda \in \Lambda$ \Comment{mean across $\val$}
  \State $\lambda^* \gets \arg\min_{\lambda \in \Lambda} \err_{-\test,\lambda}$
  \State $f_{-\test,\lambda^*} \gets \fn{fit}(\var{outer\_folds} \setminus \test;\, \lambda^*)$
  \State \cmt{estimate test error or other statistical inference quantity using $f_{-\test,\lambda^*}$ and $\test$}
\EndFor
\end{algorithmic}
\end{algorithm}

\section{Is It Really Free?}

Steiner CV is different than standard (rerandomized) nested cross validation and therefore there must be a difference in statistical performance in \textit{some} settings. 
To understand this we first set up a formal, general description of nested cross-validation and give some theoretical results which show that Steiner CV only under-performs in narrow circumstances.
We then verify our theoretical intuition in simulation studies and quantify any loss of statistical performance.

\subsection{Setup}
Let $Z = (Z_1, \dots, Z_n) \in \mathcal{Z}^n$ be the data, drawn from a distribution $\mathbb{P}$ on a set $\mathcal{Z}^n$ (no IID assumption).
Let $\psi := \Psi(\mathbb{P})$ be an estimand of interest, which could be the mean squared error (MSE) of a particular (possibly CV-tuned) learning procedure \cite{Arlot2010-dh}, an average treatment effect (ATE) or other smooth estimand \cite{Chernozhukov2018-hu,Zheng2010-zd}, or the MSE of the estimated MSE from cross-validation of a learning procedure \cite{bates}.

Suppose for simplicity that the number of outer folds $V$ divides $n$ and that the number of inner folds $V'$ divides $V - 1$, so that all the folds below have equal sizes.
We use a vector $F = (F_1, \dots, F_n) \in \{1, \dots, V\}^n$ to denote the assignment of observation $i$ to outer fold $F_i$.
The inner fold assignment is represented by an array $F' \in \{0, 1, \dots, V'\}^{V \times n}$.
The row $F'_v = (F'_{v,1}, \dots, F'_{v,n})$ gives the inner fold assignments that are used when outer fold $v$ is held out.
We let $F'_{v,i} = 0$ if $F_i = v$, and otherwise $F'_{v,i}$ is the inner fold of row $i$.
Because of this, $F$ is redundant given the array $F'$, and each individual outer fold $\{i:F_i=v\}$ is also determined just from the inner fold assignment vector $F'_v$.
$F$ and $F'$ are considered vector-valued (or array-valued) random variables.

For an outer fold index $v$ and an inner fold index $v'$, let
\[
  Z_v = f(Z,F'_v,v) := (Z_i)_{i : F'_{v,i} = 0}
  \qquad\text{and}\qquad
  Z_{v,v'} = f'(Z,F'_v,v') := (Z_i)_{i : F'_{v,i} = v'}
\]
be the rows of outer fold $v$ and the rows of inner fold $v'$ when outer fold $v$ is held out.
In what follows we usually write $Z_v$ and $Z_{v,v'}$, suppressing the explicit dependence on $F$ and $F'$.

\paragraph{Nested CV estimators.}
A nested CV estimator of an estimand $\psi = \Psi(\mathbb P)$ has the form
\begin{align}
  \label{eq:psihat}
  \hat\Psi(Z; F, F') &:= \frac{1}{V} \sum_{v=1}^{V} \chi(Z;F'_v) \\
  \chi(Z;F'_v) &:=\mathcal F\bigl(Z_v;\  \mathcal{F}'(Z_{v,1}, \dots, Z_{v,V'})\bigr) \\
  &= \mathcal F \left(f(Z,F'_v,v);\ \mathcal F'\left((f'(Z,F'_v,v')_{v' \in \{1\dots V'\}})\right)\right),
\end{align}
for some ``inner'' and ``outer'' procedures $\mathcal F'$ and $\mathcal F$. 
These two procedures are fixed depending on the purpose of the cross-validation (see \Cref{tab:apps}).
The return type of the inner procedure and required arguments of the outer procedure also vary by the application. Typically the inner procedure returns a function, at a minimum (e.g. the selected learner refit on all the data besides the outer fold).
We presume also that the inner procedure does not depend on the order of its arguments (inner folds).
For our purposes, the outer procedure always returns a scalar.
$\hat\Psi$ and $\chi$ are constructed based on the inner and outer procedures $\mathcal F, \mathcal F'$ so they are different for different applications of nested CV (see \Cref{tab:apps}).
We suppress that dependence in the notation.

A key aspect of such a nested CV scheme is that the per-fold estimator $\chi$ only sees a single row $F'_v$ of the inner fold assignment array at a time (the inner folds corresponding to the current outer fold).
Therefore any changes in the fold assignments that do not affect the marginal distributions of the rows $F'_v$ can only affect the sampling distribution of the overall CV estimator via correlations between the per-fold estimates.
Specifically, if two inner fold assignment rows for an outer fold $v$ have the same distribution and are both independent of the data $Z$, then the per-fold estimates $\chi$ computed from them have the same distribution.

\begin{table}[htb]
\centering
\small
\begin{tabular}{@{}>{\raggedright\arraybackslash}p{0.15\textwidth}>{\raggedright\arraybackslash}p{0.3\textwidth}>{\raggedright\arraybackslash}p{0.3\textwidth}>{\raggedright\arraybackslash}p{0.17\textwidth}@{}}
\toprule
Application & Inner procedure $\mathcal F'$ returns & Outer procedure $\mathcal F$ returns & Estimand $\Psi(\mathbb P)$ \\
\midrule
(a) Error of a tuned learner
& the learner at the setting with the smallest inner CV error, refit on all the inner folds
& the mean loss of that fit on the test fold $Z_v$
& the expected error of the tuned learner trained on $n(V-1)/V$ rows \\
\addlinespace
(b) Cross-fit AIPW estimate of the ATE
& the outcome regression $\hat\mu$ and the propensity score $\hat\pi$, each tuned by inner CV and refit on all the inner folds
& the mean of the AIPW pseudo-outcome over the test fold $Z_v$
& the ATE \\
\addlinespace
(c) MSE of CV, as in \citet{bates}
& the learner at its one setting, fit on all the inner folds, and the inner CV estimate of its error
& the squared difference between the inner CV estimate and the mean loss of the fit on $Z_v$, minus an estimate of the variance of that mean loss
& the MSE of $V'$-fold CV on $n(V-1)/V$ rows \\
\bottomrule
\end{tabular}
\caption{The inner procedure $\mathcal F'$ and the outer procedure $\mathcal F$ of the nested CV estimator \cref{eq:psihat} for each application.
All losses are squared errors.}
\label{tab:apps}
\end{table}

In this formalization, standard nested cross validation and Steiner CV are differentiated only by the distribution of the inner fold assignments.
From here on, $F,F'$ denote the fold assignments of rerandomized nested CV, and $\tilde F,\tilde F'$ denote those of Steiner CV with the same numbers of inner and outer folds.
In either case, we have independence between all fold assignments and the data: $(F,F') \perp Z$ and $(\tilde F,\tilde F') \perp Z$.
For the outer folds, both $F$ and $\tilde F$ are uniformly distributed over the assignments that put $n/V$ rows in each fold.
Under rerandomization, the zeros in $F'_v$ are fixed by the elements in outer fold $v$, but the other elements jointly have a uniform distribution over all assignments that give equal splits into $V'$ inner folds. 
Moreover, outside of the placement of the zeros, the distributions of $F'_v$ and $F'_u$ are independent for two folds $v \ne u$. 
Under Steiner CV, however, the distributions of $\tilde F'_v$ and $\tilde F'_u$ are both deterministically dependent on the particular draw of the outer fold assignments $\tilde F$. We use $\hat\psi = \hat\Psi(Z; F, F')$ and $\tilde\psi = \hat\Psi(Z; \tilde F, \tilde F')$ to denote the rerandomized and Steiner CV estimates, respectively.

\subsection{Theory}
\label{sec:theory}

We present three results.
First, Steiner CV has the same finite-sample bias as rerandomized nested CV.
Second, the finite-sample variance may be different between the two.
However (third), any difference typically disappears as sample size increases.

A key observation our results build on is that, marginally, $F'_v \sim \tilde F'_v$ for each $v$. That is, the marginal distribution of inner fold assignments for a single outer fold under Steiner CV and rerandomized CV with equal fold counts is the same. Any single draw of an outer fold and its inner folds is just as likely to have been generated by either scheme.

\paragraph*{Steiner CV has the same finite-sample bias as rerandomized nested CV with equal fold counts.}
By our observation above that $F_v'$ and $\tilde F_v'$ have the same distribution, the per-fold estimates $\chi(Z; \tilde F'_v)$ and $\chi(Z; F'_v)$ also have the same distribution: $\chi(Z; \tilde F'_v) \sim \chi(Z; F'_v)$. 
Thus, by linearity of expectation,
$
\mathbb E \left[ \hat\psi \right] = \mathbb E\left[ \tilde\psi \right]
$.

\paragraph*{Steiner CV can have higher finite-sample variance than rerandomized nested CV with equal fold counts.} 
For the variance,
\begin{align}
\mathbb V\left[\tilde\psi\right]
-
\mathbb V\left[\hat\psi\right]
&= \mathbb V\left[\frac{1}{V} \sum_{v=1}^{V} \chi(Z; \tilde F'_v) \right]
- \mathbb V\left[\frac{1}{V} \sum_{v=1}^{V} \chi(Z; F'_v) \right] \\
&=\frac{\sigma^2}{V^2} \sum_{u \neq v} (\tilde\rho_{u,v} - \rho_{u,v})
\end{align}
where $\rho_{u,v} = \operatorname{Corr}[\chi(Z; F'_v), \chi(Z; F'_u)]$, similarly, $\tilde \rho_{u,v} = \operatorname{Corr}[\chi(Z; \tilde F'_v), \chi(Z; \tilde F'_u)]$, and $\sigma^2 = \mathbb V[\chi(Z; \tilde F'_v)] = \mathbb V[\chi(Z; F'_v)]$, which we assume is positive.
The equalities follow from definitions, expanding the variances over the sums, and again using that $\chi(Z; \tilde F'_v) \sim \chi(Z; F'_v)$ marginally. 
For rerandomized nested CV, the correlations $\rho_{u,v}$ are the same for all pairs of folds.
The same is true of aligned nested CV (Steiner CV with $m=2$).
However, for Steiner CV more generally, the correlations are not always the same for all pairs of folds.
Although every pair of outer folds shares exactly one block and therefore one fit, the correlations can differ depending on how the other blocks overlap.\footnote{In \Cref{tab:steiner-small}, the only cases where the pairwise correlations may not all be the same are $S(2,3,13)$, $S(2,3,15)$ and $S(2,3,19)$. For each of the latter two, there is at least one configuration where the correlations are all the same. If $m=2$ so the blocks are all pairs of outer folds (not shown in the table), the pairwise correlations are also all equal. This follows from certain symmetry properties of many Steiner systems \cite{key-shult}.}

Any difference in finite-sample variance arises from the differing \textit{correlations} between the fold-specific estimates. 
If Steiner CV has larger between-fold correlation than rerandomized nested CV, its performance is worse. 
The point of Steiner CV is to save time in the inner procedure $\mathcal F'(Z_{v,1}, \dots Z_{v,V'})$ by allowing the reuse of some internal fits from $\mathcal F'(Z_{v,1}, \dots Z_{v,V'})$ for some other outer fold $u$.
The reuse of those fits can make the output of 
$\mathcal F'(Z_{v,1}, \dots Z_{v,V'})$ and $\mathcal F'(Z_{u,1}, \dots Z_{u,V'})$ more similar to each other, and thus induce a higher correlation between the fold-specific estimates $\chi(Z; \tilde F'_v)$ and $\chi(Z; \tilde F'_u)$ than between the equivalents in rerandomized nested CV. 

But, in principle, the opposite can also happen: reusing fits might \textit{anti-correlate} estimates.
For example, in a tuning context, Steiner CV might increase the similarity of the chosen tuning parameters across outer folds, but, since the outer fold data split the sample, it could be that the creation of an outer fold for which that tuning parameter is better than average tends to create another outer fold for which the same tuning parameter is worse than average.

\paragraph*{Steiner CV is asymptotically equivalent to rerandomized nested CV with equal fold counts.}
We now consider asymptotic arguments, in which the data $Z$ and the fold assignments are sequences of random variables indexed by the sample size $n$.
In the rest of this subsection and in the proof of \namedcref{prop:asymptotic-equivalence}, a first subscript $n$ marks this dependence: $F_n$, $F'_n$, $\tilde F_n$ and $\tilde F'_n$ are the fold assignments, $F'_{n,v}$ and $\tilde F'_{n,v}$ are the rows of $F'_n$ and $\tilde F'_n$ for outer fold $v$, and $\psi_n$ and $\sigma_n^2$ are the estimand $\psi$ and the per-fold variance $\sigma^2$ at sample size $n$.

This section's result formalizes the intuitive notion that as long as the inner fold assignments do not asymptotically contribute to the overall variance of rerandomized nested CV estimates, then using Steiner CV does not make a difference in the estimator's sampling distribution.
In the appendix, we also show that this is the case in the major applications of interest.

In the limits below, the numbers of folds $V$ and $V'$ and the Steiner system stay fixed as $n \to \infty$ through multiples of $V$.
Assuming a positive per-fold variance $\sigma_n^2$, let
\[
  \kappa_n
  := \frac{\mathbb E\bigl[\mathbb V[\chi(Z;F'_{n,v}) \mid Z, F_n]\bigr]}{\mathbb V[\chi(Z;F'_{n,v})]}
\]
be the inner-split variance share: the average share of the per-fold variance of rerandomized nested CV that comes from the draw of the inner folds alone.
By the random assignment of outer folds, neither the inner-split variance share $\kappa_n$ nor the per-fold variance $\sigma_n^2$ depends on the specific outer fold $v$.

\begin{textAtEnd}
\subsection{Proof of \autoref{prop:asymptotic-equivalence}}
\label{pf:asymptotic-equivalence}
\end{textAtEnd}
\begin{propositionE}[Asymptotic equivalence][text link={The proof is in \autoref{pf:asymptotic-equivalence}.}]
\label{prop:asymptotic-equivalence}
If the inner-split variance share $\kappa_n \to 0$ as $n \to \infty$, then the error $\{\tilde\psi_n - \psi_n\}/\sigma_n$ of Steiner CV, scaled by the per-fold standard deviation $\sigma_n$, converges in distribution if and only if the scaled error $\{\hat\psi_n - \psi_n\}/\sigma_n$ of rerandomized nested CV does, and the two limits are equal.
If this limit exists and is not a point mass, then
$\mathbb V[\tilde\psi_n]/\mathbb V[\hat\psi_n] \to 1$.
\end{propositionE}

\begin{proofE}

In this proof, we build the rerandomized CV fold assignments $F_n$ and $F'_n$ from those of Steiner CV so that the two share their outer folds.
We set $F_n := \tilde F_n$  and draw the rerandomized inner folds $F'_n$ given $F_n$.

The rest of the proof rests on the per-fold identity
\[
  \mathbb E\bigl[\{\chi(Z;\tilde F'_{n,v}) - \chi(Z;F'_{n,v})\}^2\bigr] = 2\kappa_n\sigma_n^2,
\]
which we now proceed to prove.
Let
\[
  \bar\chi_{n,v} := \mathbb E\bigl[\chi(Z;F'_{n,v}) \bigm| Z, F_n\bigr]
\]
be the per-fold estimate for outer fold $v$ on data $Z$, averaged over all possible randomizations of inner folds.
Adding and subtracting the inner-split mean $\bar\chi_{n,v}$ inside the square gives
\begin{align*}
  \mathbb E\bigl[\{\chi(Z;\tilde F'_{n,v}) - \chi(Z;F'_{n,v})\}^2\bigr]
  &= \mathbb E\bigl[\{\chi(Z;\tilde F'_{n,v}) - \bar\chi_{n,v}\}^2\bigr]
   + \mathbb E\bigl[\{\chi(Z;F'_{n,v}) - \bar\chi_{n,v}\}^2\bigr] \\
  &\quad - 2\,\mathbb E\bigl[\{\chi(Z;\tilde F'_{n,v}) - \bar\chi_{n,v}\}\{\chi(Z;F'_{n,v}) - \bar\chi_{n,v}\}\bigr].
\end{align*}

The final (cross term) here is zero.
Given the data $Z$ and the outer folds $F_n$, the Steiner estimate $\chi(Z;\tilde F'_{n,v})$ is fixed, because the Steiner inner folds $\tilde F'_n$ are a function of the outer folds $\tilde F_n = F_n$.
The inner-split mean $\bar\chi_{n,v}$ is also fixed given $(Z,F_n)$, by its definition.
The rerandomized deviation $\chi(Z;F'_{n,v}) - \bar\chi_{n,v}$ has conditional mean zero given $(Z,F_n)$, again by the definition of the inner-split mean.
So the product in the cross term has conditional mean zero given $(Z,F_n)$, and by the tower property its mean is zero too.

The second term is the expected conditional variance $\mathbb E\bigl[\mathbb V[\chi(Z;F'_{n,v}) \mid Z, F_n]\bigr]$.
By the definition of the inner-split variance share $\kappa_n$, it equals $\kappa_n\sigma_n^2$, where $\sigma_n^2$ is again the per-fold variance.

The first term also equals $\kappa_n\sigma_n^2$.
To show this, we write the Steiner deviation $\chi(Z;\tilde F'_{n,v}) - \bar\chi_{n,v}$ and the rerandomized deviation $\chi(Z;F'_{n,v}) - \bar\chi_{n,v}$ as one function evaluated at two arguments that have the same law.
Under rerandomization, given the data $Z$ and the outer folds $F_n$, the inner folds $F'_{n,v}$ split the rows outside outer fold $v$ uniformly at random into $V'$ inner folds of equal size.
So the inner-split mean $\bar\chi_{n,v}$ depends on the outer folds $F_n$ only through which rows lie in outer fold $v$.
These rows are the zeros of the rerandomized row $F'_{n,v}$.
They are also the zeros of the Steiner row $\tilde F'_{n,v}$, because the two schemes share the outer folds $F_n = \tilde F_n$.
Hence the rerandomized deviation is a fixed function of the pair $(Z,F'_{n,v})$, and the Steiner deviation is the same function of the pair $(Z,\tilde F'_{n,v})$.
The two pairs have the same law, because the rows $\tilde F'_{n,v}$ and $F'_{n,v}$ have the same law, as noted at the start of \cref{sec:theory}, and both rows are independent of the data $Z$.
So the two deviations have the same law and the same expectation.

Adding the three terms gives the per-fold identity above.

Next we bound the difference of the two estimators.
By the definition of a nested CV estimator in \cref{eq:psihat}, the difference $\tilde\psi_n - \hat\psi_n$ is the average over the $V$ outer folds of the per-fold differences $\chi(Z;\tilde F'_{n,v}) - \chi(Z;F'_{n,v})$.
Minkowski's inequality and the per-fold identity give
\[
  \sqrt{\mathbb E\left[(\tilde\psi_n - \hat\psi_n)^2\right]}
  \le \frac{1}{V} \sum_{v=1}^{V} \sqrt{\mathbb E\bigl[\{\chi(Z;\tilde F'_{n,v}) - \chi(Z;F'_{n,v})\}^2\bigr]}
  = \sigma_n\sqrt{2\kappa_n}.
\]

To show the two estimates have the same limiting distribution, let $(\hat\psi_n - \psi_n)/\sigma_n$ be the scaled error of rerandomized nested CV.
The scaled error of Steiner CV is then $(\hat\psi_n - \psi_n)/\sigma_n + (\tilde\psi_n - \hat\psi_n)/\sigma_n$.
By Chebyshev's inequality and the bound on the difference, for each $\epsilon > 0$,
\[
  \mathbb P\bigl(|\tilde\psi_n - \hat\psi_n| > \epsilon\sigma_n\bigr)
  \le \frac{\mathbb E\bigl[(\tilde\psi_n - \hat\psi_n)^2\bigr]}{\epsilon^2\sigma_n^2}
  \le \frac{2\kappa_n}{\epsilon^2},
\]
which tends to zero by assumption.
So the scaled difference $(\tilde\psi_n - \hat\psi_n)/\sigma_n$ tends to zero in probability.
If the rerandomized scaled error $(\hat\psi_n - \psi_n)/\sigma_n$ converges in distribution, then by Slutsky's lemma the Steiner scaled error $(\hat\psi_n - \psi_n)/\sigma_n + (\tilde\psi_n - \hat\psi_n)/\sigma_n$ must converge to the same limit since the second term converges to zero.
The converse follows in the same way.

To prove the variance ratio converges to one, suppose that the scaled rerandomization error $(\hat\psi_n - \psi_n)/\sigma_n$ converges in distribution to some random variable $W$ that is not a point mass.
By the triangle inequality and the bound on the difference $\tilde\psi_n - \hat\psi_n$,
\[
  \bigl|\mathbb V[\tilde\psi_n]^{1/2} - \mathbb V[\hat\psi_n]^{1/2}\bigr|
  \le \mathbb V[\tilde\psi_n - \hat\psi_n]^{1/2}
  \le \sigma_n\sqrt{2\kappa_n}.
\]
The estimand $\psi_n$ and the per-fold standard deviation $\sigma_n$ are numbers that depend only on $n$, not random variables.
So subtracting $\psi_n$ from the rerandomized estimate $\hat\psi_n$ leaves its variance unchanged, and dividing by $\sigma_n$ divides its variance by $\sigma_n^2$.
Taking square roots, the standard deviation of the rerandomized estimate is
\[
  \mathbb V[\hat\psi_n]^{1/2}
  = \sigma_n\,\mathbb V\bigl[(\hat\psi_n - \psi_n)/\sigma_n\bigr]^{1/2}.
\]
Whenever the variance of the scaled error $(\hat\psi_n - \psi_n)/\sigma_n$ is positive, dividing the bound on the difference of the standard deviations by this standard deviation gives
\[
  \biggl|\frac{\mathbb V[\tilde\psi_n]^{1/2}}{\mathbb V[\hat\psi_n]^{1/2}} - 1\biggr|
  \le \sqrt{\frac{2\kappa_n}{\mathbb V\bigl[(\hat\psi_n - \psi_n)/\sigma_n\bigr]}}.
\]
The inner-split variance share $\kappa_n$ tends to zero, so the right side tends to zero if the variance of the scaled error stays away from zero, that is, if $\liminf_n \mathbb V[(\hat\psi_n - \psi_n)/\sigma_n] > 0$.

To show that $\liminf_n \mathbb V[(\hat\psi_n - \psi_n)/\sigma_n] > 0$, let $\hat\psi_n^*$ be an independent copy of the rerandomized estimate $\hat\psi_n$, and let $W^*$ be an independent copy of the limit $W$.
The rerandomized estimate $\hat\psi_n$ has a finite variance because its standard deviation is at most the per-fold standard deviation.
The copy $\hat\psi_n^*$ has the same law as $\hat\psi_n$ and is independent of it, so expanding the square gives
\[
  \mathbb E\bigl[(\hat\psi_n - \hat\psi_n^*)^2\bigr]
  = 2\,\mathbb E[\hat\psi_n^2] - 2\,\mathbb E[\hat\psi_n]\,\mathbb E[\hat\psi_n^*]
  = 2\,\mathbb V[\hat\psi_n],
\]
and hence
\[
  \mathbb V\bigl[(\hat\psi_n - \psi_n)/\sigma_n\bigr]
  = \frac{\mathbb E\bigl[(\hat\psi_n - \hat\psi_n^*)^2\bigr]}{2\sigma_n^2}.
\]

Because the scaled error $(\hat\psi_n - \psi_n)/\sigma_n$ converges in distribution to $W$, its characteristic function converges pointwise to that of $W$.
The scaled difference $(\hat\psi_n - \hat\psi_n^*)/\sigma_n$ is the scaled error minus an independent copy of it, so its characteristic function is the squared modulus of that of the scaled error.
So this characteristic function converges pointwise to the squared modulus of that of $W$, which is the characteristic function of $W - W^*$.
By Lévy's continuity theorem, the scaled difference $(\hat\psi_n - \hat\psi_n^*)/\sigma_n$ converges in distribution to $W - W^*$.
The portmanteau lemma, applied to the nonnegative continuous function $x \mapsto x^2$, then gives
\[
  \liminf_n 2\,\mathbb V\bigl[(\hat\psi_n - \psi_n)/\sigma_n\bigr]
  = \liminf_n \mathbb E\bigl[\{(\hat\psi_n - \hat\psi_n^*)/\sigma_n\}^2\bigr]
  \ge \mathbb E\bigl[(W - W^*)^2\bigr].
\]
The right side is positive, because the limit $W$ is not a point mass, so the difference $W - W^*$ is not zero almost surely.
\end{proofE}

For all of the nested CV applications we consider in this paper (tuning, cross-fitting, inference on CV estimates; see \Cref{tab:apps}), it is indeed the case that the inner fold assignments don't matter asymptotically under relatively weak conditions (see Appendix~\ref{sec:aims} for proofs).\footnote{
The conditions we use in the proofs are stronger than they need to be since they prove that the inner-split variance share $\kappa_n$ tends to zero. 
This is a high-level sufficient condition to establish asymptotic equivalence, but it is not a necessary condition.
}
Therefore using rerandomization vs. Steiner CV should make no difference in large samples for all of these applications.
It is fair to say, then, that Steiner CV is usually statistically ``free'' in the asymptotic setting.

\subsection{Simulations}

The theory gives us insight into when Steiner CV might perform worse than rerandomized CV: specifically, we should expect variance inflation when the sample is small and when Steiner CV induces large correlations between the per-fold estimates. 
But the theory doesn't give us an idea of how large the variance inflation can be.
In this section we attempt to construct an exemplary ``worst-case scenario'' that exacerbates the weaknesses of Steiner CV. 
We find that, even in this case, any variance inflation is small, sensitive to our setup, and varies by application.
Code for our simulations can be found at \githubrepo{alejandroschuler/cvcf}.

\paragraph{Setup}

In this subsection, a row of the data is a triple $(X, A, Y)$ of covariates $X \in [-1,1]^5$, a binary treatment $A$ and an outcome $Y$, drawn from
\begin{equation}
\label{eq:sim-dgp}
\begin{gathered}
  X \sim \mathrm{Uniform}\bigl([-1,1]^5\bigr),
  \qquad
  A \mid X \sim \mathrm{Bernoulli}\{\pi(X)\},
  \qquad
  Y \mid X, A \sim N\{\mu(X,A),\, 1\},
  \\
  \pi(x) := \operatorname{expit}\{2(x_1 - x_2/2)\},
  \qquad
  \mu(x,a) := \tfrac34 x_1 + 1.8 \sin(3 x_2) + 2a,
\end{gathered}
\end{equation}
where $x = (x_1, \dots, x_5)$, $\pi$ is the propensity score, $\mu$ is the outcome regression, $\operatorname{expit}(t) := 1/(1+e^{-t})$, and $N\{\mu(X,A), 1\}$ is the normal distribution with mean $\mu(X,A)$ and variance 1.

In each run of the simulation, we draw $n = 200$ rows\footnote{When $V$ does not divide $n$, as for $V = 13$ below, each outer fold has $\lfloor n/V \rfloor$ or $\lceil n/V \rceil$ rows.}
and use them in the three nested CV applications of \cref{tab:apps}.
Our first application is a standard problem where the task is to estimate the generalization error of a tuned learner that predicts $Y$ from $(X, A)$ under squared-error loss.
We do model selection with CV on the inner folds and estimate MSE on the outer folds after refitting the chosen learner.
In the second application, we estimate the average treatment effect $\psi = \mathbb E[\mu(X,1) - \mu(X,0)] = 2$ using tuned cross-fitting.
We use the inner CV to perform model selection for the outcome regression $\mu$ and the propensity score $\pi$, and the outer folds for cross-fitting and assembly of the final, standard AIPW estimator \cite{Chernozhukov2018-hu}.
Lastly, we do inference on the CV-MSE of a fixed learner using the nested CV procedure of \citet{bates}.

Each tuned learner chooses among a library of candidates by inner CV, as in \cref{tab:apps}.
For the outcome regression library, we select between ridge regression on the main terms of $(X, A)$ at 15 penalties evenly spaced on the log scale from $10^{-4}$ to $10^{3}$, and a classification and regression tree (CART) grown to depth 6 and cut at each depth from 1 to 6.
The propensity library selects between logistic regression on the main terms of $X$ with an $L_2$ penalty, at inverse penalty strengths $10^{-3}, 10^{-2}, \dots, 10^{3}$, and a classification tree cut at each depth from 1 to 4. 
Estimated propensity scores are truncated to $[0.025, 0.975]$.
For the third application we use a depth-2 regression tree.

In the base case, we construct each estimate with aligned nested CV (Steiner CV with block size $m = 2$) and with rerandomized CV.
We run both with $V = 5$ outer folds and $V' = 4$ inner folds.
Each run draws a new dataset and one assignment of outer folds that is shared between both schemes.

We report the relative difference of MSEs
$$
\frac{\mathbb E[(\tilde\psi-\psi)^2] - \mathbb E[(\hat\psi-\psi)^2]}{\mathbb E[(\hat\psi-\psi)^2]},
$$
which also measures the scaled variance difference since any biases in the numerator terms cancel.
We estimate each expectation by its mean over the runs.
In the first and third applications the estimand $\psi$ has no closed form, but the estimates of both schemes are unbiased for it, so we use the mean of all these estimates in its place.
We also report the relative difference of the mean processor (CPU) times of a run: the mean time under Steiner CV minus the mean time under rerandomized CV, divided by the mean time under rerandomized CV.
The CPU time of a run covers drawing the folds, fitting the learners and computing the estimates of all three applications. 
We share the fits across the three different applications of nested CV in our simulation code so the runtimes are the same for all of them.
We use \mthSimRuns runs in each condition.

Our simulation and choice of learner library are engineered to be unfavorable to Steiner CV.
By the theory, the two schemes can differ much only when the draw of the inner folds adds much to the variance of a per-fold estimate, and each of our choices makes that more likely.
We use a small sample, since we know differences disappear asymptotically.
We use decision trees to increase instability of the learners \citep{breiman_bagging_1996}.
Moreover, the DGP is designed so that OLS and the depth-2 tree tend to nearly tie in MSE while giving very different estimated functions.
That means that a small change in the inner CV errors can flip the choice and change the test error.
We use $V = 5$ to couple the inner CVs of different outer folds strongly under Steiner CV: any two outer folds share one of their four inner fits and three of their four inner validation folds.

We also repeat the experiment under five changes to the base case, one at a time:
\begin{itemize}
    \item \textbf{More folds}: we replace aligned CV using $(V,V') = (5,4)$ with aligned CV using $(V,V')=(13,12)$, comparing to $(13,12)$-fold rerandomized CV.
    Under Steiner CV, the inner folds are built from taking or combining outer folds, so observations that share an outer fold are always held out together in every inner CV.
    This common grouping can make the inner CVs for different outer folds err in the same direction.
    With more outer folds, each outer fold is smaller, so the common groupings tie together fewer pairs of observations.
    We expect that to make the inner CVs behave more like rerandomized CV.
    \item \textbf{More outer folds only}: we replace aligned CV using $(V,V') = (5,4)$ with Steiner CV using $S(2,4,13)$, corresponding to $(V,V')=(13,4)$, and compare it with rerandomized CV with $V = 13$ and $V' = 4$. 
    By the same logic as in the more folds condition, we expect Steiner CV to perform more closely to rerandomized CV. 
    However, fewer inner folds allows for fewer blocks in the Steiner system and thus a greater computational benefit over rerandomized CV.
    \item \textbf{Larger sample}: we increase the sample size to $n = 2000$.
    \namedcref{prop:asymptotic-equivalence} implies that at larger sample sizes we should see the variance gap disappear.
    \item \textbf{Stable learners}: we remove the trees from both libraries in the first two applications and use OLS instead of a tree in the third application.
    More stable learners should reduce the overall variability of the per-fold estimates, making Steiner CV behave more like rerandomized CV.
    \item \textbf{Repetition}: in each run of the base case, we also average the estimates over four repetitions of aligned CV and three of rerandomized CV.
    In this case we expect the statistical advantage to be in \textit{favor} of Steiner CV, since it can computationally afford more repetitions, which should wash away any per-repetition disadvantage.
\end{itemize}

\paragraph{Results}

\begin{table}[t]
\centering
\small
\begin{tabular}{@{}lcccc@{}}
\toprule
& \multicolumn{3}{c}{Relative difference of MSEs (\%)} & \\
\cmidrule(lr){2-4}
Condition
& \begin{tabular}[b]{@{}c@{}}(a) Error of a\\ tuned learner\end{tabular}
& \begin{tabular}[b]{@{}c@{}}(b) AIPW estimate\\ of the ATE\end{tabular}
& (c) MSE of CV
& \begin{tabular}[b]{@{}c@{}}Relative difference\\ of CPU times (\%)\end{tabular} \\
\midrule
Base case & \resSimBaseErr & \resSimBaseAte & \resSimBaseMse & \resSimBaseTime \\
More folds & \resSimFoldsErr & \resSimFoldsAte & \resSimFoldsMse & \resSimFoldsTime \\
More outer folds only & \resSimSteinerErr & \resSimSteinerAte & \resSimSteinerMse & \resSimSteinerTime \\
Larger sample & \resSimLargeErr & \resSimLargeAte & \resSimLargeMse & \resSimLargeTime \\
Stable learners & \resSimStableErr & \resSimStableAte & \resSimStableMse & \resSimStableTime \\
Repetition & \resSimRepetitionErr & \resSimRepetitionAte & \resSimRepetitionMse & \resSimRepetitionTime \\
\bottomrule
\end{tabular}
\caption{The relative difference of the MSEs of Steiner and rerandomized nested CV for each application of \cref{tab:apps}, in the base case and under each change to it, and the relative difference of their mean CPU times per run.
A positive value means that Steiner CV has the larger MSE or takes more time.
All Monte-Carlo standard errors (Delta method based on paired runs) are below 0.9.}
\label{tab:sim}
\end{table}

The results, given in \Cref{tab:sim}, show that Steiner CV can indeed pay a finite-sample variance penalty, but that it is small even in adversarial situations and easily diminished by a variety of factors including sample size, more outer folds, and learner stability. All of these changes diminish the variance penalty regardless of the application.\footnote{
With the exception of more folds in the tuning application (within Monte Carlo error).
}
However, the penalty does depend strongly on the application. The variance penalty is essentially nonexistent for cross-fit AIPW estimators. This is likely because such estimators are first-order insensitive to small changes in nuisance function estimation \cite{Chernozhukov2018-hu}. On the other hand, estimating generalization error after tuning is mildly sensitive to the use of Steiner CV, and doing inference on CV error is moderately sensitive in the worst-case base scenario. 

The repetition case shows that repeating Steiner CV is an easy way to defuse any statistical downside.
One repetition of Steiner CV takes less time than one of rerandomized CV, so Steiner CV can be repeated more often at a lower total cost.
With four repetitions of aligned CV against three of rerandomized CV, Steiner CV has the smaller MSE in every application and still takes less time.

\section{Discussion}
\label{sec:discussion}
Aligned nested CV and the more general Steiner system CV can run much more quickly than standard nested CV by caching model fits. While we found uses of aligned nested CV in a small number of code repositories, its computational benefits do not appear to be widely known.
The computational benefit usually comes at a minimal statistical cost vis-\`a-vis standard nested CV with inner and outer folds of the same sizes, which is avoidable with repetition.
Moreover, the statistical cost arises mostly in small-sample settings where computation is often cheap enough that the choice between Steiner and rerandomized CV is irrelevant.

Steiner systems exist only for some numbers of outer folds $V$ and folds per block $m$, meaning that the choice of the number of inner and outer folds cannot be arbitrary. This limitation might be relaxed at the cost of having slightly different inner training set sizes and/or numbers of inner folds, which would complicate the theoretical analysis.

\bibliographystyle{plainnat}
\bibliography{refs}

\appendix

\section{Proofs}
\label{sec:proofs}

\printProofs

\section{The inner-split variance share for three applications of nested CV}
\label{sec:aims}

This appendix shows that the inner-split variance share $\kappa_n$ tends to zero for each application in \cref{tab:apps} under mild conditions. 
The final result of \namedcref{prop:asymptotic-equivalence} does not strictly require $\kappa_n \to 0$, however, so the regularity conditions we require below are stronger than needed for our final aim.
Circumventing the inner-split variance share $\kappa_n$, however, would require proofs that are longer, more bespoke, and more complicated.

Throughout this appendix we presume the data $Z_n = (Z_{n,1}, \dots, Z_{n,n})$ are IID from a distribution $Z_i \sim \mathbb P$ that is the same for every sample size $n$ (this is a change from the notation in the paper where $[Z_1 \dots Z_n] \sim \mathbb P$).
In this appendix, $Z$ denotes a single row drawn from $\mathbb P$, and $\mathcal Z$ is the set of its values.
Let $\ell(g)(z)$ be a loss function, e.g. $\ell(g)([x,y]) = [y-g(x)]^2$ for squared error where $z=(x,y)$.
For a function $h$ on $\mathcal Z$, we use the empirical process notation $\mathbb P h := \int h\,d\mathbb P$ and $\|h\| := (\mathbb P h^2)^{1/2}$ where the expectation $\mathbb P$ does not average over any randomness in $h$.
For an outer fold $v$ and an inner fold $v'$, let $\mathbb P_{n,v}h$, $\mathbb P_{n,-v}h$ and $\mathbb P_{n,v,v'}h$ be the means of $h(Z_{n,i})$ over the rows $i$ of outer fold $v$, over the rows outside outer fold $v$, and over the rows of inner fold $v'$ (where $v'$ is defined relative to outer fold $v$).

The main tool used in this appendix bounds the variance due to the inner split by the MSE between the per-fold estimate $\chi$ and any random variable that depends only on the data and outer folds.
If such a variable can be found that sends that MSE to zero quickly enough to fight the per-fold variance $\sigma_n^2$, then the inner-split variance share $\kappa_n$ tends to zero.

\begin{lemma}[Split-free bound]
\label{lem:split-free-bound}
For each sample size $n$, let $C_n$ be any random variable with finite variance that is a function of the data $Z_n$ and the outer folds $F_n$.
Then
\[
  \kappa_n\sigma_n^2 \le \mathbb E\bigl[\{\chi(Z_n;F'_{n,v}) - C_n\}^2\bigr].
\]
\end{lemma}

\begin{proof}
By the definition of the inner-split variance share $\kappa_n$,
\[
  \begin{aligned}
    \kappa_n\sigma_n^2
    &= \mathbb E\bigl[\mathbb V[\chi(Z_n;F'_{n,v}) \mid Z_n, F_n]\bigr] \\
    &= \mathbb E\Bigl[\mathbb E\bigl[\{\chi(Z_n;F'_{n,v}) - \mathbb E[\chi(Z_n;F'_{n,v}) \mid Z_n, F_n]\}^2 \bigm| Z_n, F_n\bigr]\Bigr] \\
    &\le \mathbb E\bigl[\{\chi(Z_n;F'_{n,v}) - C_n\}^2\bigr].
  \end{aligned}
\]
The inequality holds because the conditional mean minimizes the conditional mean square error, and the statistic $C_n$ is fixed given the data $Z_n$ and the outer folds $F_n$.
\end{proof}

\begin{proposition}[Test-fold mean of a fitted function]
\label{prop:kappa-fold-mean}
Let $\eta_0$ be a fixed function or tuple of functions which we call the nuisance.
For each value $\eta$ of the nuisance let $\varphi_\eta$ be a function on $\mathcal Z$, with $\varphi := \varphi_{\eta_0}$.
For outer fold $v$, let $\hat\eta_{n,v}$ be an estimate of the nuisance that depends only on the rows outside outer fold $v$ and on the inner fold assignments $F'_{n,v}$.

Suppose that the per-fold estimate is the test-fold mean of the fitted function $\varphi_{\hat\eta_{n,v}}$, i.e. $\chi(Z_n;F'_{n,v}) = \mathbb P_{n,v}\varphi_{\hat\eta_{n,v}}$. 
Suppose further that the function $\varphi$ at the nuisance $\eta_0$ satisfies $0 < \mathbb V[\varphi(Z)] < \infty$, and that the fitted function is consistent, in that $\mathbb E\|\varphi_{\hat\eta_{n,v}} - \varphi\|^2 \to 0$.

If the mean of the fitted function converges faster than $n^{-1/2}$, in the sense that
\[
  n\,\mathbb E\bigl[(\mathbb P\varphi_{\hat\eta_{n,v}} - \mathbb P\varphi)^2\bigr] \to 0,
\]
then the inner-split variance share $\kappa_n \to 0$.
\end{proposition}

\begin{proof}
The plan is to show that the per-fold estimate is within $o(n^{-1/2})$ in mean square of the test-fold mean of the fixed function $\varphi$ (which does not depend on the inner folds), then to bound the per-fold variance $\sigma_n^2$ from below, and then to apply \namedcref{lem:split-free-bound}.
In this proof, let $C_n := \mathbb P_{n,v}\varphi$, the test-fold mean of the function $\varphi$ at the nuisance $\eta_0$.
Adding and subtracting the mean $\mathbb P\varphi_{\hat\eta_{n,v}}$ of the fitted function gives
\[
  \chi(Z_n;F'_{n,v}) - C_n
  = (\mathbb P_{n,v} - \mathbb P)(\varphi_{\hat\eta_{n,v}} - \varphi)
  + (\mathbb P\varphi_{\hat\eta_{n,v}} - \mathbb P\varphi).
\]

For the first term, condition on the outer folds $F_n$, the inner fold assignments $F'_{n,v}$ and the rows outside outer fold $v$.
Given these, the estimate $\varphi_{\hat\eta_{n,v}}$ is fixed and the $n/V$ rows of outer fold $v$ are IID draws from the row distribution $\mathbb P$. Thus the first term is a mean of $n/V$ IID terms with mean zero.
The variance of a mean of IID terms, the bound of a variance by the second moment, and the consistency condition together give
\[
  \begin{aligned}
    n\,\mathbb E\bigl[\{(\mathbb P_{n,v} - \mathbb P)(\varphi_{\hat\eta_{n,v}} - \varphi)\}^2\bigr]
    &= V\,\mathbb E\bigl\|(\varphi_{\hat\eta_{n,v}} - \varphi) - \mathbb P(\varphi_{\hat\eta_{n,v}} - \varphi)\bigr\|^2 \\
    &\le V\,\mathbb E\|\varphi_{\hat\eta_{n,v}} - \varphi\|^2
    \to 0.
  \end{aligned}
\]
The square of a sum of two terms is at most twice the sum of their squares, so 
$$
\begin{aligned}
n\,\mathbb E\bigl[\{\chi(Z_n;F'_{n,v}) - C_n\}^2\bigr] &= n\,\mathbb E\bigl[\{(\mathbb P_{n,v} - \mathbb P)(\varphi_{\hat\eta_{n,v}} - \varphi)
  + (\mathbb P\varphi_{\hat\eta_{n,v}} - \mathbb P\varphi)\}^2\bigr] \\
&\le 2n\,\mathbb E\bigl[\{(\mathbb P_{n,v} - \mathbb P)(\varphi_{\hat\eta_{n,v}} - \varphi)\}^2\bigr]
    + 2n\,\mathbb E\bigl[(\mathbb P\varphi_{\hat\eta_{n,v}} - \mathbb P\varphi)^2\bigr] \\
    &\to 0
\end{aligned}
$$
because the first term tends to zero by the display above and the second by the rate condition.

Next we bound the per-fold variance from below.
The test-fold mean $C_n$ averages $n/V$ IID draws of the function $\varphi$ at the nuisance $\eta_0$, evaluated at one row, so $n\,\mathbb V[C_n] = V\,\mathbb V[\varphi(Z)]$.
By Minkowski's inequality, the per-fold standard deviation satisfies
\[
  \begin{aligned}
    n^{1/2}\sigma_n
    &\ge \bigl(n\,\mathbb V[C_n]\bigr)^{1/2} - \bigl(n\,\mathbb V[\chi(Z_n;F'_{n,v}) - C_n]\bigr)^{1/2} \\
    &\ge \bigl(V\,\mathbb V[\varphi(Z)]\bigr)^{1/2} - \bigl(n\,\mathbb E\bigl[\{\chi(Z_n;F'_{n,v}) - C_n\}^2\bigr]\bigr)^{1/2}.
  \end{aligned}
\]
The last term tends to zero by the limit above, so
\[
  \liminf_{n} n\sigma_n^2 \ge V\,\mathbb V[\varphi(Z)] > 0.
\]
\Namedcref{lem:split-free-bound} and the two limits then give
\[
  \kappa_n
  \le \frac{n\,\mathbb E\bigl[\{\chi(Z_n;F'_{n,v}) - C_n\}^2\bigr]}{n\sigma_n^2}
  \to 0.
  \qedhere
\]
\end{proof}

\Namedcref{prop:kappa-fold-mean} covers any cross-fit estimator whose per-fold estimate is the mean over the test fold of a function estimated out-of-fold.
A leading use case is the one-step estimator (often also called the double machine learning estimator) of a pathwise differentiable estimand $\mathbb P\varphi$, where $\varphi - \mathbb P\varphi$ is an influence function of the estimand and the estimated function $\varphi_{\hat\eta_{n,v}}$ is an estimate of the uncentered influence function $\varphi$.
For these estimators the difference $\mathbb P\varphi_{\hat\eta_{n,v}} - \mathbb P\varphi$ is the second-order remainder of the von Mises expansion \cite{Kennedy2022-xx}.
The consistency and rate conditions of the proposition thus reduce to the usual conditions requiring the estimated influence function to be consistent and the remainder to be $o(n^{-1/2})$, here in mean square.

\Namedcref{cor:kappa-tuned-error}, below, also applies the proposition to the tuning and error estimator setting, with the loss of the tuned learner as the estimated function.
In the tuning and CV inference settings, the data are taken to be $Z = (X, Y)$, with covariates $X \in \mathcal X$ and an outcome $Y \in \mathcal Y$.
For a function $g$ on $\mathcal X$, $\|g\|$ is the norm of the function $(x, y) \mapsto g(x)$ on $\mathcal Z$.
For a function $g^*: \mathcal X \to \mathcal Y$, we say that the loss is \emph{smooth at $g^*$}, with constant $K$, if, for all functions $g, g': \mathcal X \to \mathcal Y$ and every point $z = (x, y)$,
\[
  |\ell(g)(z) - \ell(g')(z)| \le K\,|g(x) - g'(x)|
  \qquad\text{and}\qquad
  |\mathbb P\ell(g) - \mathbb P\ell(g^*)| \le K\,\|g - g^*\|^2.
\]
The first inequality says that the loss is Lipschitz in the prediction.
The second says that the risk grows at most quadratically with the distance from $g^*$.

\begin{corollary}[Error of a tuned learner]
\label{cor:kappa-tuned-error}
Let $\hat g_{n,v}$ be the learner selected via inner CV for outer fold $v$, refit on the rows outside outer fold $v$, and let $g^* : \mathcal X \to \mathcal Y$ be a fixed function.
Suppose that the loss is smooth at $g^*$ with constant $K$ and that $0 < \mathbb V[\ell(g^*)(Z)] < \infty$.
If the tuned learner converges to $g^*$ in the sense that
\[
  n\,\mathbb E\|\hat g_{n,v} - g^*\|^4 \to 0,
\]
then the inner-split variance share $\kappa_n \to 0$.
\end{corollary}

\begin{proof}
The loss smoothness and Jensen's inequality give the consistency condition:
\[
  \mathbb E\|\ell(\hat g_{n,v}) - \ell(g^*)\|^2
  \le K^2\,\mathbb E\|\hat g_{n,v} - g^*\|^2
  \le K^2\bigl(\mathbb E\|\hat g_{n,v} - g^*\|^4\bigr)^{1/2}
  \to 0.
\]
The quadratic bound in the smoothness of the loss also gives the rate condition:
\[
  n\,\mathbb E\bigl[\{\mathbb P\ell(\hat g_{n,v}) - \mathbb P\ell(g^*)\}^2\bigr]
  \le K^2 n\,\mathbb E\|\hat g_{n,v} - g^*\|^4
  \to 0.
\]
So \namedcref{prop:kappa-fold-mean} gives the claim. In this setting, the per-fold estimate is $\chi(Z_n;F'_{n,v}) = \mathbb P_{n,v}\ell(\hat g_{n,v})$, the mean loss on outer fold $v$ of the tuned learner $\hat g_{n,v}$.
\end{proof}

The rate condition says that the squared distance $\|\hat g_{n,v} - g^*\|^2$ of the tuned learner $\hat g_{n,v}$ from the fixed function $g^*$ is $o(n^{-1/2})$ in mean square, so the tuned learner converges to $g^*$ faster than $n^{-1/4}$, the usual rate for cross-fitting.

\paragraph*{}
\Namedcref{prop:kappa-cv-mse}, below, covers the CV inference setting, in which nested CV estimates the MSE of CV as per \citet{bates}.
In the rest of this appendix, let $\hat g_{n,v}$ be the fit of the learner on the rows outside outer fold $v$, let $\hat g_{n,v,v'}$ be its fit on the rows outside outer fold $v$ and inner fold $v'$. 
Let
\[
  \hat R_{n,v} := \frac{1}{V'}\sum_{v'=1}^{V'} \mathbb P_{n,v,v'}\ell(\hat g_{n,v,v'})
  \qquad\text{and}\qquad
  \hat L_{n,v} := \mathbb P_{n,v}\ell(\hat g_{n,v})
\]
be the inner CV estimate of the risk $\mathbb P\ell(\hat g_{n,v})$ of the fit $\hat g_{n,v}$, and the test loss of that fit on outer fold $v$.
Also let $D_{n,v}$ be a statistic of the rows of outer fold $v$ and the fit $\hat g_{n,v}$ that estimates the variance of the test loss $\hat L_{n,v}$ about the risk $\mathbb P\ell(\hat g_{n,v})$.
The inner procedure returns the fit $\hat g_{n,v}$ and the inner CV estimate $\hat R_{n,v}$, and the outer procedure returns the per-fold estimate
\begin{equation}
  \label{eq:chi-cv-mse}
  \chi(Z_n;F'_{n,v}) = (\hat R_{n,v} - \hat L_{n,v})^2 - D_{n,v}.
\end{equation}
\citet{bates} take $D_{n,v}$ to be the sample variance of the losses $\ell(\hat g_{n,v})(Z_{n,i})$ over the rows $i$ of outer fold $v$, divided by the number $n/V$ of those rows.

To see what the per-fold estimate $\chi(Z_n;F'_{n,v})$ estimates, add and subtract the risk $\mathbb P\ell(\hat g_{n,v})$ in the squared gap between the inner CV estimate and the test loss.
Given the folds and the rows outside outer fold $v$, the inner CV estimate $\hat R_{n,v}$ is fixed and the test loss $\hat L_{n,v}$ has mean $\mathbb P\ell(\hat g_{n,v})$, so the cross term has mean zero and
\[
  \mathbb E\bigl[(\hat R_{n,v} - \hat L_{n,v})^2\bigr]
  = \mathbb E\bigl[\{\hat R_{n,v} - \mathbb P\ell(\hat g_{n,v})\}^2\bigr]
  + \mathbb E\bigl[\{\hat L_{n,v} - \mathbb P\ell(\hat g_{n,v})\}^2\bigr].
\]
The first term on the right is the MSE of the inner CV estimate as an estimate of the risk of the fit $\hat g_{n,v}$, which is the estimand: the MSE of $V'$-fold CV on $n(V-1)/V$ rows.
The statistic $D_{n,v}$ of \citet{bates} estimates the second term without bias, so the per-fold estimate $\chi(Z_n;F'_{n,v})$ estimates the MSE of CV without bias.
The proof of \namedcref{prop:kappa-cv-mse} uses only that $D_{n,v}$ is a function of the rows of outer fold $v$ and the fit $\hat g_{n,v}$, so it holds for any such choice of $D_{n,v}$.

\begin{proposition}[MSE of CV]
\label{prop:kappa-cv-mse}
For inference on CV error, let $\chi$ be the per-fold estimate \eqref{eq:chi-cv-mse}, and let $g^*: \mathcal X \to \mathcal Y$ be a fixed function.
Suppose that the loss is smooth at $g^*$ with constant $K$, that $|\ell(g)(z)| \le M$ for a constant $M$, every function $g: \mathcal X\to \mathcal Y$ and every point $z$.
Suppose also that the per-fold variance satisfies $\liminf_{n} n^2\sigma_n^2 > 0$, and that, for the gap between the inner CV estimate and the test loss, $n^2\,\mathbb E[(\hat R_{n,v} - \hat L_{n,v})^4]$ is bounded.

If the inner fits converge to $g^*$ in the sense that, for each inner fold $v'$,
\[
  n^2\,\mathbb E\|\hat g_{n,v,v'} - g^*\|^8 \to 0,
\]
then the inner-split variance share $\kappa_n \to 0$.
\end{proposition}

\begin{proof}
The plan is to replace the inner CV estimate $\hat R_{n,v}$ by a statistic of the data and the outer folds, with an error that is $o(n^{-1/2})$ in fourth mean; this replacement is the key step.
In this proof, let
\[
  \bar R_{n,v} := \mathbb P_{n,-v}\ell(g^*) + \mathbb E[\mathbb P\ell(\hat g_{n,v,1})] - \mathbb P\ell(g^*),
\]
a function of the data $Z_n$ and the outer folds $F_n$, and let $\Delta_{n,v} := \hat R_{n,v} - \bar R_{n,v}$ be the replacement error.
The inner folds of outer fold $v$ have equal sizes and partition the rows outside it, so $V'^{-1}\sum_{v'} \mathbb P_{n,v,v'} = \mathbb P_{n,-v}$, and by symmetry the expected risk $\mathbb E[\mathbb P\ell(\hat g_{n,v,v'})]$ of the inner fit does not depend on the inner fold $v'$.
In this proof, for each inner fold $v'$, also let
\[
  U_{n,v,v'} := (\mathbb P_{n,v,v'} - \mathbb P)\{\ell(\hat g_{n,v,v'}) - \ell(g^*)\}
  \quad\text{and}\quad
  T_{n,v,v'} := \mathbb P\ell(\hat g_{n,v,v'}) - \mathbb E[\mathbb P\ell(\hat g_{n,v,v'})].
\]
Adding and subtracting the risk $\mathbb P\ell(\hat g_{n,v,v'})$ of the inner fit and the risk $\mathbb P\ell(g^*)$ of the fixed function $g^*$ in each term of the inner CV estimate $\hat R_{n,v}$ then gives
\[
  \Delta_{n,v} = \frac{1}{V'}\sum_{v'=1}^{V'} (U_{n,v,v'} + T_{n,v,v'}).
\]

Next we bound the first part $U_{n,v,v'}$.
In this proof, let $k_n := n(V-1)/(VV')$ be the number of rows in an inner fold, and let
\[
  \hat w_{n,v,v'} := \ell(\hat g_{n,v,v'}) - \ell(g^*) - \mathbb P\{\ell(\hat g_{n,v,v'}) - \ell(g^*)\}
\]
be the centered difference between the loss of the inner fit and the loss of the fixed function $g^*$, so that $U_{n,v,v'} = \mathbb P_{n,v,v'}\hat w_{n,v,v'}$ and $\mathbb P\hat w_{n,v,v'} = 0$.
The bound $M$ on the loss, and the bound of a variance by the second moment, give
\[
  |\hat w_{n,v,v'}| \le 4M
  \qquad\text{and}\qquad
  \mathbb P\hat w_{n,v,v'}^2 \le \|\ell(\hat g_{n,v,v'}) - \ell(g^*)\|^2 \le 4M^2.
\]
Given the folds and the rows outside outer fold $v$ and inner fold $v'$, the function $\hat w_{n,v,v'}$ is fixed, and the $k_n$ rows of inner fold $v'$ are IID draws from the data distribution $\mathbb P$.
Expand the fourth power of the mean $U_{n,v,v'}$ over the rows $i$ and $j$ of inner fold $v'$.
A product in which some row appears exactly once has mean zero, which gives the first line below.
The IID draws give the second line, the two bounds above give the third, and $k_n \ge 1$ and the bound of a variance by the second moment give the fourth:
\[
  \begin{aligned}
    \mathbb E[U_{n,v,v'}^4]
    &= \frac{1}{k_n^4}\Bigl\{\sum_{i}\mathbb E\bigl[\hat w_{n,v,v'}(Z_{n,i})^4\bigr] + 3\sum_{i \ne j}\mathbb E\bigl[\hat w_{n,v,v'}(Z_{n,i})^2\,\hat w_{n,v,v'}(Z_{n,j})^2\bigr]\Bigr\} \\
    &= \frac{1}{k_n^3}\,\mathbb E\bigl[\mathbb P\hat w_{n,v,v'}^4\bigr] + \frac{3(k_n-1)}{k_n^3}\,\mathbb E\bigl[(\mathbb P\hat w_{n,v,v'}^2)^2\bigr] \\
    &\le \Bigl(\frac{16}{k_n} + 12\Bigr)\frac{M^2}{k_n^2}\,\mathbb E\bigl[\mathbb P\hat w_{n,v,v'}^2\bigr] \\
    &\le \frac{28M^2}{k_n^2}\,\mathbb E\|\ell(\hat g_{n,v,v'}) - \ell(g^*)\|^2.
  \end{aligned}
\]
Because $n/k_n = VV'/(V-1)$, this bound, then the Lipschitz bound in the smoothness of the loss, then Jensen's inequality and the rate condition give
\[
  \begin{aligned}
    n^2\,\mathbb E[U_{n,v,v'}^4]
    &\le 28M^2\Bigl(\frac{VV'}{V-1}\Bigr)^2\,\mathbb E\|\ell(\hat g_{n,v,v'}) - \ell(g^*)\|^2 \\
    &\le 28M^2K^2\Bigl(\frac{VV'}{V-1}\Bigr)^2\,\mathbb E\|\hat g_{n,v,v'} - g^*\|^2 \\
    &\le 28M^2K^2\Bigl(\frac{VV'}{V-1}\Bigr)^2\bigl(\mathbb E\|\hat g_{n,v,v'} - g^*\|^8\bigr)^{1/4}
    \to 0.
  \end{aligned}
\]
For the second part $T_{n,v,v'}$, Minkowski's inequality, then Jensen's inequality, then the quadratic bound in the smoothness of the loss give
\[
  \begin{aligned}
    n^2\,\mathbb E[T_{n,v,v'}^4]
    &\le n^2\Bigl(\mathbb E\bigl[\{\mathbb P\ell(\hat g_{n,v,v'}) - \mathbb P\ell(g^*)\}^4\bigr]^{1/4} + \bigl|\mathbb E[\mathbb P\ell(\hat g_{n,v,v'})] - \mathbb P\ell(g^*)\bigr|\Bigr)^4 \\
    &\le 16\,n^2\,\mathbb E\bigl[\{\mathbb P\ell(\hat g_{n,v,v'}) - \mathbb P\ell(g^*)\}^4\bigr] \\
    &\le 16K^4 n^2\,\mathbb E\|\hat g_{n,v,v'} - g^*\|^8
    \to 0.
  \end{aligned}
\]
Minkowski's inequality over the terms of the replacement error $\Delta_{n,v}$ and these two limits give
\[
  \bigl(n^2\,\mathbb E[\Delta_{n,v}^4]\bigr)^{1/4}
  \le \frac{1}{V'}\sum_{v'=1}^{V'}\Bigl\{\bigl(n^2\,\mathbb E[U_{n,v,v'}^4]\bigr)^{1/4} + \bigl(n^2\,\mathbb E[T_{n,v,v'}^4]\bigr)^{1/4}\Bigr\}
  \to 0.
\]

In this proof, also let $C_n := (\bar R_{n,v} - \hat L_{n,v})^2 - D_{n,v}$, which is a function of the data $Z_n$ and the outer folds $F_n$, because $\hat g_{n,v}$ is trained on all the rows outside outer fold $v$.
The difference of two squares gives
\[
  \chi(Z_n;F'_{n,v}) - C_n = \Delta_{n,v}\{2(\hat R_{n,v} - \hat L_{n,v}) - \Delta_{n,v}\}.
\]
Cauchy--Schwarz, then Minkowski's inequality, give
\[
  \begin{aligned}
    n^2\,\mathbb E\bigl[\{\chi(Z_n;F'_{n,v}) - C_n\}^2\bigr]
    &\le \bigl(n^2\,\mathbb E[\Delta_{n,v}^4]\bigr)^{1/2}\bigl(n^2\,\mathbb E\bigl[\{2(\hat R_{n,v} - \hat L_{n,v}) - \Delta_{n,v}\}^4\bigr]\bigr)^{1/2} \\
    &\le \bigl(n^2\,\mathbb E[\Delta_{n,v}^4]\bigr)^{1/2}\Bigl\{2\bigl(n^2\,\mathbb E[(\hat R_{n,v} - \hat L_{n,v})^4]\bigr)^{1/4} + \bigl(n^2\,\mathbb E[\Delta_{n,v}^4]\bigr)^{1/4}\Bigr\}^2.
  \end{aligned}
\]
The first factor tends to zero by the limit of the replacement error, and the second is bounded by the condition on the gap $\hat R_{n,v} - \hat L_{n,v}$ between the inner CV estimate and the test loss.
So \namedcref{lem:split-free-bound} and the condition on the per-fold variance give
\[
  \kappa_n
  \le \frac{n^2\,\mathbb E\bigl[\{\chi(Z_n;F'_{n,v}) - C_n\}^2\bigr]}{n^2\sigma_n^2}
  \to 0.
  \qedhere
\]
\end{proof}

\end{document}